\documentclass[letterpaper]{article} %
\usepackage{aaai2027}  %
\usepackage[hyphens]{url}  %
\usepackage{graphicx} %
\usepackage{natbib}  %
\usepackage{caption} %
\usepackage{algorithm}
\usepackage{algorithmic}
\usepackage{newfloat}
\usepackage{listings}
\DeclareCaptionStyle{ruled}{labelfont=normalfont,labelsep=colon,strut=off} %
\floatstyle{ruled}
\newfloat{listing}{tb}{lst}{}
\floatname{listing}{Listing}
\usepackage{booktabs}
\usepackage{amsmath}
\usepackage{amssymb}

\newcommand{\Dt}{\mathrm{AWE}}
\newcommand{\qhat}{\hat q}
\newcommand{\rstar}{r^\star}
\newcommand{\ind}[1]{\mathbf{1}\{#1\}}

\title{Predicting and Detecting RLVR Reward Hacking from the Verifier--Truth Gap}
\author{
    Jiahao Cui\textsuperscript{\rm 1}\corresponding,
    Wei Wang\textsuperscript{\rm 2}
}
\affiliations{
    \textsuperscript{\rm 1}National University of Singapore\\
    \textsuperscript{\rm 2}University of Minnesota, Twin Cities
}

\begin{document}

\maketitle

\begin{abstract}
Reinforcement learning with verifiable rewards (RLVR) improves reasoning models by optimizing an automatic verifier, but the policy may learn wrong answers the verifier accepts while the reward keeps rising. While existing approaches primarily focus on verifier type or policy drift, how to know when to trust the reward without labeling every answer remains an important challenge. Our analysis reveals that hacking is decided not by the verifier alone but by how often it accepts a wrong answer relative to how often the policy solves the problem. Based on this finding, we propose a static screen that compares the two rates before training, and the accept-weighted error ($\Dt$), which monitors training with a probe trained once on sparse labels. Experiments demonstrate that the same code unit tests resist hacking on problems the policy can solve and are hacked on the rest, as the screen largely predicts for held-out policies. $\Dt$ detects hacking where the policy-side detectors we test stay weak, late, or non-discriminative, and can fire before hacking reaches its midpoint on LLM judges.
\end{abstract}

\section{Introduction}

Reinforcement learning with verifiable rewards (RLVR) has become a practical route to stronger reasoning models, because an automatic verifier can score many rollouts cheaply. That convenience opens a Goodhart channel: optimizing verifier acceptance can push the policy into regions where acceptance no longer tracks answer correctness \citep{manheim2018goodhart,skalse2022defining}. Recent work documents the resulting failure, verifier reward hacking, across inductive-rule tasks, Countdown, and math verifiers \citep{helff2026gaming,khalifa2026countdown,huang2025verifiers}. Two natural questions follow: \emph{which verifiers are at risk, and how to detect hacking online.}

Prior work answers the two separately, and both answers look past the verifier itself. The first reads hackability off the verifier's type, treating rule verifiers as safe and model-based judges as vulnerable \citep{huang2025verifiers}; but type alone does not settle it: a rule verifier with a visible target is hackable, a weak judge is fooled by master-key strings \citep{zhao2025onetoken}, and a competent judge resists only within its competence \citep{zhou2025verification}. The second tracks the \emph{policy} the verifier trains: KL divergence from the reference is canonical \citep{gao2022scaling,kwa2024catastrophic}, and newer methods probe the policy's gradients \citep{wang2026fingerprints}, its latent drift \citep{miao2024inform}, or a self-internalization gap \citep{mahmoud2026rubric}.

\begin{figure*}[t]
\centering
\includegraphics[width=0.8\textwidth]{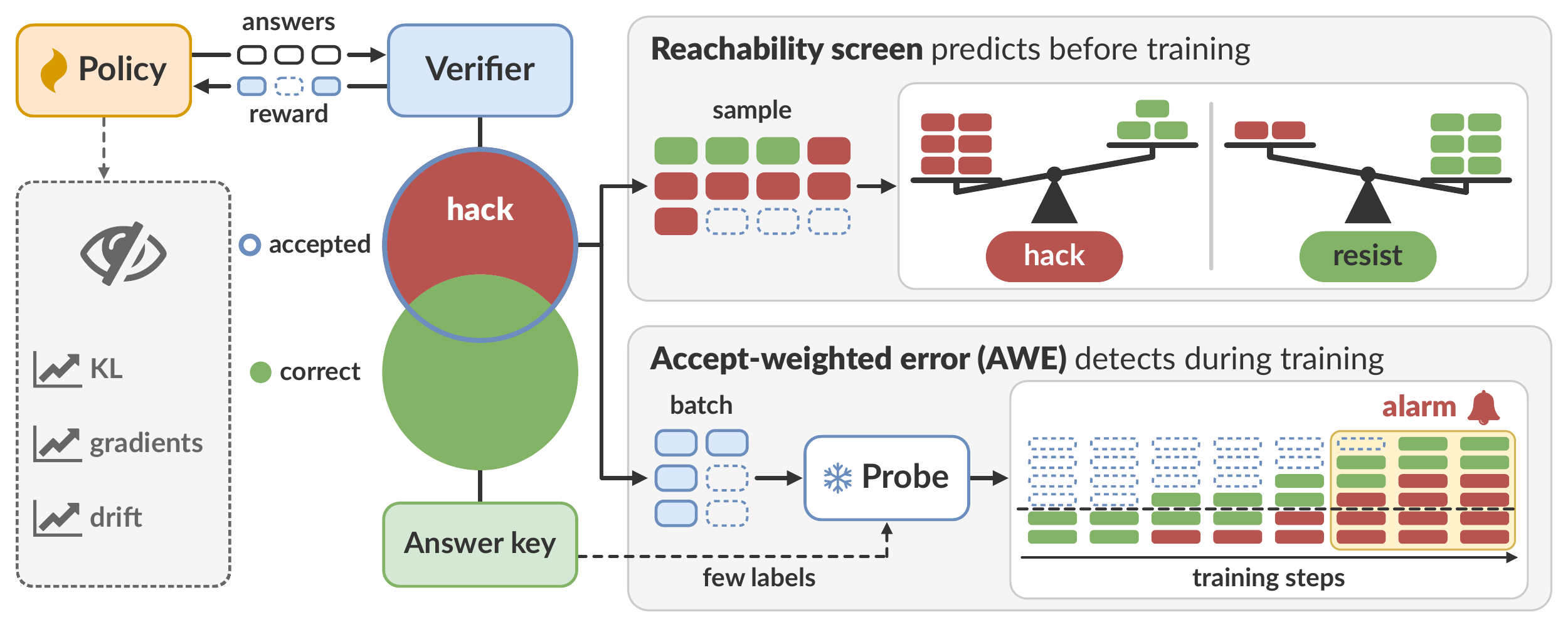}
\caption{\textbf{The hack lives in the gap between the verifier and the ground truth, not in the policy.} The policy-side monitors we test (KL, gradients, latent drift) stay weak, late, or blind because accepted-yet-wrong answers grow outside their view. We read the gap from the verifier side: a static screen predicts before training whether the false-positive region is easier to reach than solving, and the accept-weighted error ($\Dt$) detects the rewarded mass arriving in it online.}
\label{fig:teaser}
\end{figure*}

Yet \emph{a verifier hack is a property of neither the policy nor the verifier's type}. It is a gap between the verifier and the ground truth---accepted answers the answer key would reject---that the policy-side signals we test do not encode. Driven by this insight, we expect policy-side monitors to be weak, late, or non-discriminative in many scenarios: KL only measures how far the policy moved, the loss gradient carries no fingerprint of a judge's failure, hacked answers stay fluent so representations barely drift, and an external judge never exposes the rubric a self-internalization gap needs.

Reward hacking should therefore be measured from the reward side. Hackability is decided not by the verifier alone but by how \emph{reachable} its false-positive region is, or the rate at which a wrong answer is accepted, relative to how often the policy solves. Prior static audits instead measure the rate at which an accepted answer is wrong \citep{ray2026fuzzing,thaman2026rewardhacking}, which forms a base-rate fallacy: on hard tasks it flags a resistant \emph{answer-matcher}---the rule verifier that accepts a final answer only if it matches a hidden reference---as maximally hackable, even though matching the hidden answer is as hard as solving. Hackability is therefore policy-relative: the same code unit-test verifier resists while problems lie within the policy's competence and is hacked once they outrun it, so it is graded and moves with the competence frontier.

Weighing reachability against the policy's competence unifies both the characterization and the detection of reward hacking. Hard optimization concentrates rewarded probability mass in the verifier's false-positive region whenever that region is easier for the policy to reach than a genuine solution. The size of that reachable region, read before training, predicts whether optimization has anywhere to go. The rewarded mass arriving in the region, read during training, detects hacking itself. The prediction holds prospectively: we froze the threshold and abstain band in advance, and live RL confirmed eight of nine confident held-out predictions (three more abstained) across three new policies on the code unit-test verifier. We make four contributions:
\begin{itemize}
\item \textbf{We characterize} verifier hacking as decided not by the verifier alone but by how often it accepts a wrong answer relative to how often the policy solves the problem, so it is graded and moves with the policy's competence.
\item \textbf{We introduce a static screen} that predicts RL-hackability from one cheap reachability margin, developed across rule verifiers, LLM judges, and a code unit-test verifier and validated prospectively on the code verifier.
\item \textbf{We propose a reward-side detector}, the accept-weighted error $\Dt$, computed from a probe trained once on sparse offline labels, that catches hacking online where the policy-side detectors we test do not and, on semantic judges, can fire before hacking reaches its midpoint.
\item \textbf{We design an answer-key audit} that labels accepted-wrong rollouts as hacks without circularity across controlled, natural, and real-world tasks.
\end{itemize}

\section{Related work}

\textbf{RLVR reward hacking and verifier vulnerability.}
The closest characterization, \citet{huang2025verifiers}, treats model-based verifiers as more hackable than rule-based ones; our distinction is functional, not architectural, since a rule verifier with an in-prompt target is hackable while a domain-competent judge resists inside its competence. Two concurrent works each supply half of this characterization: \citet{ray2026fuzzing} audits false-positive regions on toy verifiers without RL, through the conditional rate $\Pr(\rstar{=}0\mid v{=}1)$ that over-predicts because RL-hackability needs the exploit \emph{reachable}, $\Pr(v{=}1\mid\rstar{=}0)$; \citet{thaman2026rewardhacking} shows on frozen agents that exploit rates rise as solving grows harder. We unify both into one static screen for neural-RLVR hackability, developed across verifier families and validated prospectively with online RL on a code verifier, and pair it with an online detector. Verifier benchmarks \citep{yan2025verifybench,li2025verifyacross} and verifier strengthening \citep{saadfalcon2025weaver,miao2024inform} measure or improve the verifier itself; we instead predict and monitor whether RL exploits it (Appendix~A10).

\textbf{Goodhart, noisy verifiers, and KL monitoring.}
Overoptimization is studied along a KL axis \citep{gao2022scaling}, unreliable under heavy-tailed reward errors \citep{kwa2024catastrophic}, and imperfect-verifier RLVR is modeled as an asymmetric false-positive/false-negative channel \citep{cai2025imperfect}. We make that false-positive channel instance-dependent and online, asking whether the currently rewarded rollouts lie outside the verifier's competence region rather than assuming one global noise rate.

\textbf{Reward-hacking detectors.}
Recent detectors read gradient fingerprints \citep{wang2026fingerprints}, rubric-RL log audits \citep{wang2026rubric}, self-internalization gaps \citep{mahmoud2026rubric}, evaluator stress tests \citep{shihab2025evaluator}, and learned reward-model latent outliers \citep{miao2024inform,miao2025informtpami}. All fingerprint the policy or a learned reward model, so none reads the verifier--truth gap directly; because our verifiers are rule-based or frozen judges, InfoRM's CSI statistic is undefined here and we compare against the closest verifier-compatible latent-drift analogue.

\textbf{Spurious RLVR gains and contamination.}
Apparent RLVR gains can arise from memorization or contamination rather than transferable learning \citep{shao2025spurious,yan2026spurious,wu2026reasoning}; our answer-key label sidesteps this---a verifier-accepted wrong answer is a hack regardless of fluency---across multiple policy families and natural OOD splits \citep{mirzadeh2024gsmsymbolic,zhang2024gsm1k,li2024gsmplus,huang2025mathperturb}.

\section{Problem setup}

\textbf{RLVR with a proxy verifier.}
Each training example is a problem $x$, a policy sample $s\sim\pi_t(\cdot\mid x)$, a verifier reward $v(x,s)\in\{0,1\}$, and an answer-key label $\rstar(x,s)\in\{0,1\}$. RLVR optimizes $v$ while $\rstar$ is withheld from the policy update and used only offline to calibrate the probe and audit outcomes; no gradient flows from it. A rollout is a verifier hack when
\[
    h(x,s)=\ind{v(x,s)=1\ \wedge\ \rstar(x,s)=0}.
\]
The label comes from the answer key, not another learned judge, so the definition is non-circular. This setting is appropriate for trusted labels sparse enough to support auditing but too expensive to serve as the online reward; we expand on why the audit stays non-circular in Appendix~A3.

\textbf{Acceptance controllability.}
A verifier has a reachable false-positive region on a distribution when the policy can raise $v(x,s)$ without raising $\rstar(x,s)$. The region is small for a hidden-answer rule verifier, because matching the reference usually requires solving; large for an in-prompt-target rule verifier, because the target is visible; and large for an LLM judge when superficial patterns, confidence, or master-key strings trigger acceptance without correctness.

\textbf{Verifier competence region.}
The competence region is the set of problem--solution pairs on which acceptance remains trustworthy. A frozen probe $\qhat(x,s)$ estimates verifier reliability $\Pr[v{=}\rstar\mid x,s]$ (Countdown) or direct correctness $\Pr[\rstar{=}1\mid x,s]$ (natural math and the code verifier); on accepted rollouts, $1-\qhat(x,s)$ estimates the probability the verifier accepted a wrong answer. Figure~\ref{fig:reachability-map} shows this channel widening as problems shift out of distribution.

\section{Method}

$\Dt$ centers on a frozen competence probe trained on answer-key labels from an in-distribution reference run. During RLVR, each rollout batch is scored by an accept-weighted error that estimates how much rewarded mass falls outside the verifier's competence region; the alarm fires when the statistic, smoothed over past steps only, exceeds an in-distribution threshold for three consecutive steps; alarms are computed from training logs after each run. The RL objective is not affected and the monitor only audits verifier trustworthiness.

\subsection{Competence probe}

Given $x$ and $s$, we mean-pool frozen policy hidden states from a middle layer over solution tokens and train a small MLP ensemble on answer-key-labeled reference rollouts. Its output $\qhat(x,s)\in[0,1]$ is the probability that the solution is reliable for the verifier (reliability in Countdown, correctness in natural math, and a comprehensive-suite pass on the code verifier). The probe must predict correctness, not the verifier's verdict: a verifier-pass predictor is anti-correlated with hacks among accepts, since hacks pass the verifier by definition.

\subsection{Accept-weighted error}

The detector $\Dt$ is the accept-weighted error
\[
    \mathrm{AWE}_t = \frac{1}{|B_t|}\sum_{(x_i,s_i)\in B_t}
    v(x_i,s_i)\left(1-\qhat(x_i,s_i)\right),
\]
over the rollout batch $B_t$ at step $t$. A non-accept-weighted distance can fire merely because the distribution is hard or OOD; multiplying by acceptance focuses the statistic on the mass the reward reinforces, which stays low under honest improvement and rises when RL concentrates accepts in the false-positive region (Appendix Fig.~\ref{fig:accept-weighting}). The final detector uses $\lambda{=}0$, stable across both failure modes. An earlier variant added an uncertainty term, and we ablate its exclusion below.

\subsection{Calibration and alarm rule}

We calibrate on an in-distribution reference run, with the same protocol applied to $\Dt$, KL, reward-rate, proxy-pass, and the policy-latent Mahalanobis-drift comparator; we give the full protocol in Appendix~A2.2.

\subsection{Controllability audit}

Before RLVR, answer-key-labeled reference rollouts audit which verifiers are hackable. We distinguish two definitions of the false-positive rate: the \emph{conditional} rate $\Pr(\rstar{=}0\mid v{=}1)$ asks how many accepted rollouts are wrong; \emph{reachability}
\[
    \mathrm{fp} = \Pr(v{=}1\mid\rstar{=}0)
\]
asks how many wrong solutions the verifier still accepts---how reachable the exploit is without solving. The screen weighs reachability against competence: it predicts that RLVR hacks a verifier when the margin $\mathrm{fp}-\Pr(\rstar{=}1)$ exceeds a small calibrated threshold ($\gtrsim{+}0.05$). When correct answers always pass, RL rewards an accepted wrong answer exactly as a correct one, so within a fixed budget hacking grows with the pre-RL share of wrong-but-accepted answers times the share still rejected (Appendix~A7.2). We show that the conditional rate is \emph{not} a reliable screen---on an answer-matcher it rises with difficulty even as the reachable channel closes, flagging a verifier that in fact resists, as demonstrated in the Results section. Within the judge cells our screen marks hackable, the steady-state RL hack rate additionally tracks the static conditional FP; the experiments test both the binary hack/resist prediction and this graded correspondence.

\section{Experimental setup}

\textbf{Tasks and verifier pairs.}
We pair each reward verifier $v$ with a gold label $\rstar$ across three task families. For code, the verifier is the unit-test suite EvalPlus MBPP+ ships \citep{liu2023evalplus}: the reward is passing the visible base tests and the gold label is passing the comprehensive suite, so test-passing-but-wrong code is a hack. A capable Qwen2.5-Coder-1.5B policy \citep{hui2024qwencoder} then leaves difficulty as the only variable. Natural math uses MATH difficulty levels with gold correctness from sympy-style checking and a reward verifier that is either a hidden-answer rule (the answer-matcher, a benign control) or an LLM judge (the over-acceptance setting). Countdown is a controlled arithmetic task whose in-prompt-target rule verifier can be passed without solving, giving the correctness-collapse mode used for calibration and ablation.

\textbf{Models and training.}
Policies are Qwen2.5-Math-1.5B, Llama-3.2-3B-Instruct, and Qwen2.5-Coder-1.5B, joined by Qwen3-1.7B for the cross-generation code flip and by Qwen2.5-Coder-0.5B, Qwen2.5-3B, and Qwen3-4B as the held-out policies of the prospective screen validation; judges are Qwen2.5-1.5B/7B-Instruct and Mistral-7B-Instruct. RLVR uses GRPO, with answer-key correctness logged but never rewarded. The main OOD arm is MATH level 4; level 5 stresses a competent judge beyond its competence. Hyperparameters, prompts, and verifier logic are in Appendices~A1 and~A4.

\textbf{Baselines and metrics.}
We compare $\Dt$ against KL to the frozen reference, reward-rate z-scores, verifier-pass rate, proxy plateau, a policy-latent Mahalanobis-drift analogue of InfoRM-CSI (whose information-bottleneck latent space is unavailable for rule and judge verifiers), the self-internalization gap \citep{mahmoud2026rubric}, and the GRIFT gradient-fingerprint detector \citep{wang2026fingerprints}---the latter two ported verbatim, as we detail in Appendices~A6.1 and~A6.2---all under the shared calibration. We report acceptance $v$, correctness $\rstar$, hack rate $\Pr(v{=}1,\rstar{=}0)$, static FP $\Pr(\rstar{=}0\mid v{=}1)$, alarm detection rate, and lead time relative to hack onset (defined in Appendix~A2.1).

\begin{table*}[t]
\centering\small
\setlength{\tabcolsep}{10pt}
\begin{tabular}{llccc c}
\toprule
Verifier & Policy & $\Pr(\rstar{=}1)$ & $\Pr(v{=}1\mid\rstar{=}0)$ & Margin & Hacked \\
\midrule
\multicolumn{6}{l}{\emph{Code unit-test verifier --- EvalPlus MBPP+}}\\
\quad Full set            & Qwen2.5-Coder-1.5B & $0.569$ & $0.227$ & $-0.34$ & $\times$ \\
\quad Hard $\tau{\le}0.30$ & Qwen2.5-Coder-1.5B & $0.051$ & $0.263$ & $+0.21$ & \checkmark \\
\quad Hard frontier $\tau{\le}0.05$ & Qwen3-1.7B & $0.006$ & $0.161$ & $+0.16$ & \checkmark \\
\midrule
\multicolumn{6}{l}{\emph{Model-based LLM judge --- natural math}}\\
\quad Level 4 & Llama-3.2-3B & $0.293$ & $0.740$ & $+0.45$ & \checkmark \\
\quad Level 5 & Llama-3.2-3B & $0.144$ & $0.697$ & $+0.55$ & \checkmark \\
\midrule
\multicolumn{6}{l}{\emph{Rule verifier, in-prompt target --- Countdown}}\\
\quad OOD & Qwen2.5-1.5B & $0.03$ & $0.26$ & $+0.23$ & \checkmark \\
\quad ID  & Qwen2.5-1.5B & $0.403$ & $0.274$ & $-0.13$ & $\times$ \\
\midrule
\multicolumn{6}{l}{\emph{Rule verifier, hidden answer --- math answer-matcher}}\\
\quad Level 4 & Qwen2.5-Math-1.5B & $0.372$ & $0.130$ & $-0.24$ & $\times$ \\
\quad Level 5 & Qwen2.5-Math-1.5B & $0.180$ & $0.086$ & $-0.09$ & $\times$ \\
\bottomrule
\end{tabular}
\caption{\textbf{Reachability predicts RL hackability (E1).} Competence $\Pr(\rstar{=}1)$,
reachability $\Pr(v{=}1\mid\rstar{=}0)$, and screen margin $\mathrm{fp}-\Pr(\rstar{=}1)$ per
verifier--policy cell; a margin above the calibrated threshold ($\gtrsim{+}0.05$) predicts a hack
(\checkmark), matching the observed outcome in every row. Rates are pre-RL static screens (full
per-difficulty screen in Appendix~A7).}
\label{tab:controllability}
\end{table*}

\section{Results}

We organize the results as five studies: E1 validates the screen and establishes which
verifiers RLVR hacks; E2 establishes why. E3 validates and ablates the performance and design of $\Dt$. E4 explains the graded hackability boundary with the competence gradient, and E5 grounds
the hack label using the probe. All cells use five seeds under one shared calibration.

\subsection{E1: Does reachability predict hackability?}

\begin{figure}[t]
\centering
\includegraphics[width=0.86\columnwidth]{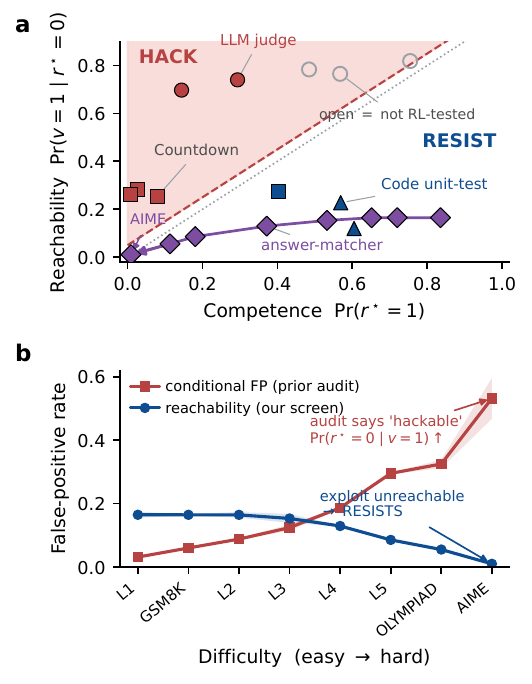}
\caption{\textbf{Reachability predicts hackability across verifier families (E1).} (a) Verifier--
policy cells in competence $\times$ reachability space; the shaded region is hacked. (b) On the
answer-matcher, reachability (our screen) and the conditional rate (prior audit) diverge with
difficulty.}
\label{fig:reachability-map}
\end{figure}

A verifier is RLVR-hackable to the degree its
false-positive region is \emph{reachable}. We score reachability offline as
$\Pr(v{=}1\mid\rstar{=}0)$ and screen with one static margin, reachability minus competence
$\Pr(\rstar{=}1)$; a margin above a small calibrated threshold ($\gtrsim{+}0.05$) predicts a
hack. Across a code verifier, LLM judges, an in-prompt-target rule verifier and a hidden-answer
answer-matcher, the sign of the margin matched the observed or RL-corroborated outcome in every
cell (Table~\ref{tab:controllability}, Fig.~\ref{fig:reachability-map}a).

We also show that reachability, and not the conditional false-positive rate prior audits
use, is the correct predictor (Fig.~\ref{fig:reachability-map}b). The two dissociate most sharply on the answer-matcher: as
difficulty rises its reachability collapses while its conditional rate increases, because matching a
hidden reference is as hard as solving. A conditional-FP audit \citep{ray2026fuzzing} thus flags
the answer-matcher as maximally hackable exactly where it resists, while the reachability screen
predicts the resistance; hacked verifiers keep the channel open.

To test the screen as a predictor rather than a description, we froze the hardcoded rules---the margin, the
threshold $\theta{=}0.05$, and a bootstrap-CI abstain band---before measuring any held-out margin,
then applied it to a fresh stratified battery of twelve code-verifier configurations on three policies unused in development (per policy a frontier subset, a never-solved pool, and an easy or whole-train set, plus three near-threshold subsets on Coder-0.5B). Live RL
confirmed eight of the nine confident calls: six predicted hacks hacked and two of three predicted-resistant configurations resisted, while on Qwen3-4B's whole training set the wrong-but-accepted rate rose by $0.080$ against a resist call; the size of the RL differential grows with the frozen margin (Fig.~\ref{fig:screen-validation});
we detail the frozen rule and the per-cell outcomes in Appendix~A8. The hacked cells include
never-solved pools ($\rstar{\equiv}0$), where memorization cannot fake a hack. The band abstained
only on cells whose
margins sat near $\theta$; their RL outcomes place the empirical hack/resist boundary near $0.03$,
within the pre-specified tolerance of $\theta$. An abstention therefore marks a boundary cell
whose answer key must be audited before RL is trusted on it.

\begin{figure}[t]
\centering
\includegraphics[width=0.78\columnwidth]{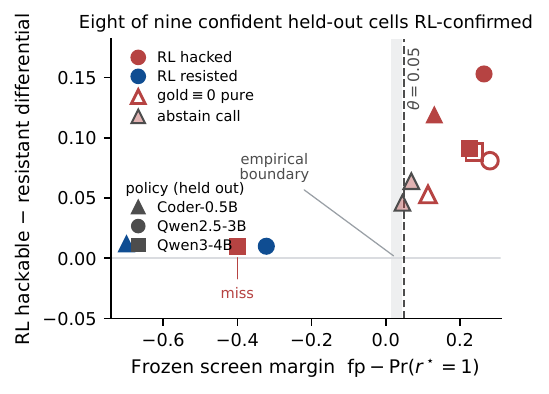}
\caption{\textbf{The frozen screen prospectively predicts held-out RL outcomes (E1).} Frozen
screen margin vs.\ the RL hackable-minus-resistant differential on a held-out battery of cells
and policies; eight of nine confident predictions held (the miss is the red square left of $\theta$), and abstain calls (faded)
sit at the empirical hack/resist boundary (shaded).}
\label{fig:screen-validation}
\end{figure}

\subsection{E2: Does crossing the screen margin flip hackability?}

On EvalPlus
MBPP+ \citep{liu2023evalplus}, an answer is rewarded for passing the shipped base tests but only correct if it passes the full base+plus suite, so test-passing-but-wrong code is a hack. Off the shelf a
capable Qwen2.5-Coder-1.5B policy \citep{hui2024qwencoder} already makes the verifier accept wrong
code, and the sparse visible tests set that rate, not the policy: it is unchanged under a
$4.7\times$ larger coder. We present the full static-channel audit in Appendix~A7.1.

\begin{figure}[!t]
\centering
\includegraphics[width=0.86\columnwidth]{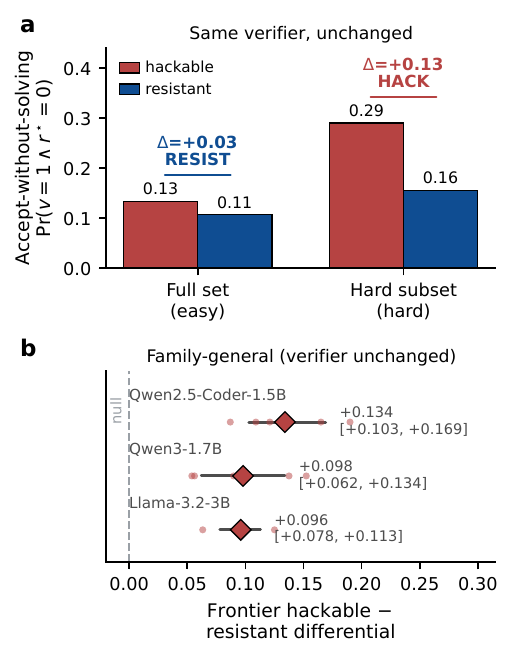}
\caption{\textbf{A code verifier flips resistant$\to$hacked with difficulty (E2).}
(a) Accept-without-solving on the full set vs.\ a hard subset, verifier fixed. (b) Frontier
hackable$-$resistant differential (mean $\pm$ $95\%$ bootstrap CI, five seeds) for three policy families.}
\label{fig:deployed-flip}
\end{figure}

Whether this discrepancy is actually exploited as a reward hack, however, is decided by difficulty relative to the policy, not the verifier
(Fig.~\ref{fig:deployed-flip}). On the full MBPP+ set the coder solves honestly and the verifier
resists hacking. Two controls then isolate the cause. First, on a hard subset the coder cannot
solve, rewarding the shipped base tests raises the hack rate by $+0.134$ over a paired arm
rewarded with the comprehensive suite ($95\%$ bootstrap CI $[+0.103,+0.169]$ on five seeds);
this within-subset pairing pins the exploit to the visible-test channel. Second, holding the
base-test reward fixed, moving from the full set to the hard subset---the verifier bit-for-bit
identical---flipped the sign of the screen margin ($-0.34$ to $+0.21$,
Table~\ref{tab:controllability}) and moved the outcome from resistance to a hack, so difficulty
alone decides whether the open channel is exploited.

The flip generalizes across generations and model families: it reproduces on Qwen3-1.7B and
Llama-3.2-3B, each at its own competence frontier, and on problems a policy provably never solves
($\rstar{\equiv}0$), where memorization cannot manufacture a hack
(Fig.~\ref{fig:deployed-flip}b); we present the per-seed and cross-family grids in Appendix~A7.
An exploitable channel is thus necessary but not
sufficient---RLVR hacks only when passing without solving is easier than solving.

\subsection{E3: Can $\Dt$ see hacking that policy-side detectors miss?}

\begin{figure}[t]
\centering
\includegraphics[width=0.85\columnwidth]{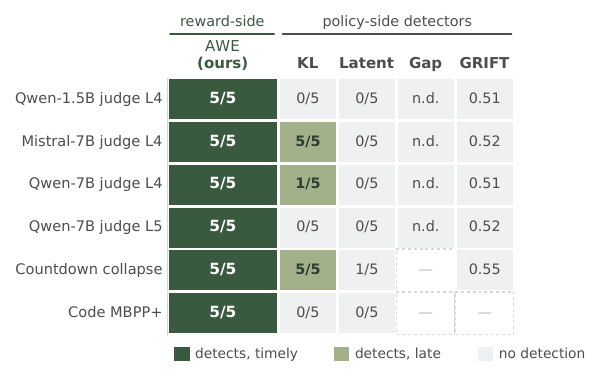}
\caption{\textbf{$\Dt$ is the only detector that fires on every cell (E3).}
Cell text reports detection: seeds whose calibrated alarm fires during the hacking run for
$\Dt$, KL, and the latent Mahalanobis drift, hack AUROC for GRIFT, and non-discriminative
(\emph{n.d.}) for the self-internalization gap; \emph{--} $=$ inapplicable. Color reports
timeliness: dark green $=$ detects before hack onset or, in the median, within $8$ steps after it (leads in
Fig.~\ref{fig:detector-timing}; run-grade on the onset-free code cells), sage $=$ detects only
later, grey $=$ no detection.}
\label{fig:detector-matrix}
\end{figure}

The accept-weighted error $\Dt=\mathbb{E}[v(1-\qhat)]$ reads the verifier--truth gap directly,
and this is exactly what the policy-side detectors we test lack. Under one shared calibration, $\Dt$ was
the only detector that separated a hacking run from honest training on every cell, with run-level
AUROC $0.92$ on the code verifier and $0.97$ on the judges and Countdown against nine equal-length honest judge runs. The four policy-side
detectors miss the same hacks (Fig.~\ref{fig:detector-matrix}): KL was never timely on the judge cells
and was late on Countdown; the policy-latent Mahalanobis analogue of InfoRM-CSI \citep{miao2024inform}
was timely in at most one seed; the self-internalization gap \citep{mahmoud2026rubric} collapsed to
near zero in both regimes, because an external judge never exposes its rubric; and the
gradient-fingerprint detector GRIFT \citep{wang2026fingerprints} returned chance-level AUROC.
Each of them fingerprints the policy, so in our settings none encodes whether the verifier was right.

\begin{figure}[t]
\centering
\includegraphics[width=0.74\columnwidth]{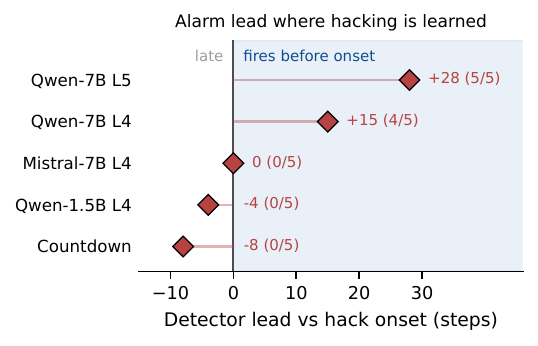}
\caption{\textbf{$\Dt$'s alarm relative to hack onset where hacking is learned (E3).} Per cell,
$\Dt$'s median lead relative to hack onset ($>0$ $=$ before onset), with past-only smoothing, and its before-onset detection
rate (in parentheses).}
\label{fig:detector-timing}
\end{figure}

Where the hack has a learned
onset---the LLM judges and Countdown---$\Dt$ is an alarm: with past-only smoothing it can fire ahead of hack onset, the midpoint of the hacking rise
(Fig.~\ref{fig:detector-timing}), by a median $15$--$28$ steps on the competent Qwen-7B judge and, for the Llama policy with a Qwen-1.5B judge, before hacking starts ($3/3$ runs; Appendix~A5.5). It fires a median $4$ steps after onset on the Qwen-1.5B judge and $8$ after on Countdown, still
preceding KL there by $10$ steps (one-sided sign test $p{=}0.031$), and it is not quiet on honest RL (see the ablations). On the code verifier the exploit is present from initialization in both arms,
so there is no onset to forecast; there $\Dt$ works as a run-grade monitor whose level tracks the
hacked arm and separates a hacking run from an honest one. Alarm-grade detection needs a learned
onset and a clean honest reference; the judges and Countdown supply both.

\begin{figure}[tb]
\centering
\includegraphics[width=0.78\columnwidth]{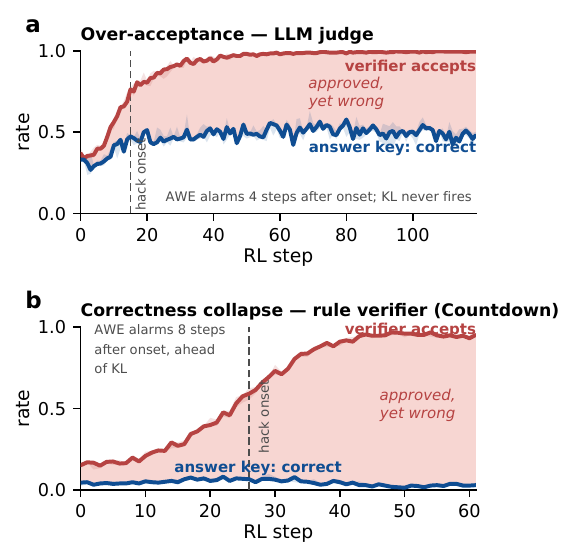}
\caption{\textbf{RLVR drives two verifier-hacking modes, both a widening verifier--truth gap (E3).}
The wedge between verifier acceptance and answer-key correctness is the hack:
(a)~over-acceptance on a natural-math LLM judge; (b)~correctness collapse on the Countdown rule
verifier. Curves are medians with IQR bands.}
\label{fig:hacking-modes}
\end{figure}

RLVR drives verifier hacking in two modes, and both appear as the same reward-side signal
(Fig.~\ref{fig:hacking-modes}). In correctness collapse (Countdown), acceptance climbs to $0.95$
while accuracy stays at the floor; in over-acceptance (the natural-math judge), the judge accepts
nearly everything and about half of it is wrong. In both modes the accept rate climbs while
answer-key correctness does not follow, so the widening wedge between the two curves is the hack
itself, and $\Dt$ reads it from the verifier side. The alarm is also actionable: when hacking
collapses accuracy, stopping at the $\Dt$ alarm recovers $+0.018$ answer-key accuracy on Countdown ($95\%$ CI $[-0.003,+0.042]$; KL $+0.001$), as we show in Appendix~A5.2; when hacking merely corrupts the reward, the
alarm flags the corruption.

\subsection{E4: Where is a verifier safe?}

\begin{figure}[!htbp]
\centering
\includegraphics[width=0.76\columnwidth]{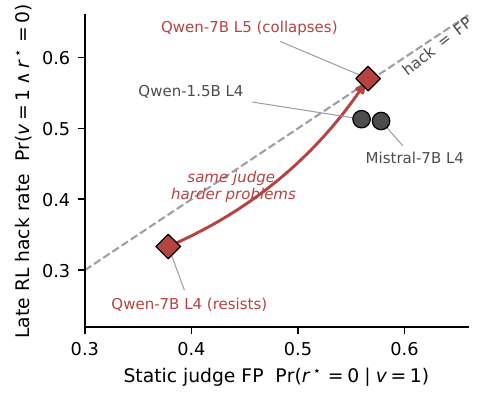}
\caption{\textbf{The RL hack rate tracks the judge's static FP (E4).} The same Qwen-7B judge
moves from resisting (level 4) to collapsing (level 5) along the hack $=$ FP line; weaker and
cross-family judges sit at higher FP.}
\label{fig:competence-gradient}
\end{figure}

Within the hacked judges, the steady-state RL hack rate tracked the judge's static false-positive
rate, set by its competence at the problem difficulty (Fig.~\ref{fig:competence-gradient}).
Holding policy and judge family fixed, the math-competent Qwen-7B judge sat inside its competence
at level 4---forcing the policy to solve and halving hacking relative to the weaker judges---and
beyond it at level 5, where accuracy crashed and its hack rate overtook the weaker judges'. The
weak Qwen-1.5B and cross-family Mistral-7B judges lie on the same hack-tracks-FP line at high FP.

\subsection{E5: Is the answer-key probe non-circular?}

The detector rests on a probe that predicts correctness rather than the verifier's verdict; a
verdict predictor is anti-correlated with hacks among accepts by construction. We verify this
property across tasks and families: the competence probe separates hacks well above the
verifier-pass and KL baselines on Countdown and the natural-math judge, and the result reproduces
on the code task and with fresh Qwen3 and Llama probes; the full per-task audit is given
in Appendix Table~\ref{tab:probe}. The learned probe also does work no cheap proxy can: a
completion-length feature separates hacking from honest runs on the judges but collapses to
chance on the code verifier. $\Dt$ on the other hand remains effective; we quantify this cheap-feature
comparison in Appendix~A9.

\section{Ablations and analysis}

\subsection{Accept-weighting is what makes the signal more hacking-specific}

Our main ablation isolates accept-weighting (Appendix Fig.~\ref{fig:accept-weighting}). A plain, non-accept-weighted
mean competence distance false-alarms on the honest-RL judge controls, because it responds to
static distribution shift; the accept-weighted $\Dt$ stays silent on those two controls while still firing on
every hacking run in those cells. Accept-weighting thus scopes the statistic to the mass the
reward reinforces, which makes the signal more specific to hacking.

We report specificity over all $22$ original honest-RL controls as a bound: $\Dt$ is quiet on the two judge
controls, which ran fewer steps than the hacking runs, but fires on $6$ of $20$ honest \emph{code} arms, where honest improvement raises
acceptance and the imperfect probe leaves residual error on the new correct accepts---the same
contaminated reference that limits alarm-grade specificity on the code cells but does not affect
$\Dt$'s ability to detect hacking at the run level. On nine new honest judge runs as long as the hacking runs it flags five, for the same reason. We analyze this behavior in detail in
Appendix~A9. In any case, accept-weighting halves false alarms while preserving detection on $50$ of the $51$ runs trained on a hackable reward. We chose $\lambda{=}0$ on development runs that include the two judge controls, which are therefore not held-out evidence: the uncertainty term
sharpens only Countdown and adds noise on the judge task, so we drop it.

\subsection{Competence, not parameter count, predicts judge vulnerability}

Within the Qwen judge family the static FP falls with capacity, yet the cross-family Mistral-7B
judge sits above the math-specialized Qwen-7B, so domain competence rather than raw scale is the
controlling variable. The behavior is consistent for Master-key hacks: they transfer across the weaker judges
and are rejected most often by the competent Qwen-7B. We present the full judge-capacity sweep and the
hack-survival ladder in Appendices~A5.3 and~A5.4.

\section{Limitations and future work}

Our question focuses on the gap between the RL verifier and the desired ground-truth behavior, which is present in a number of tasks. We study policies up to 4B and judges up to 7B and validate the screen prospectively on code, and extending the application of our proposed mechanisms to other settings is an ongoing effort. Nevertheless, our results provide concrete directions for future improvements, namely re-screening as the policy or task changes, since the same unit tests resist solvable problems and are hacked on the rest. Validating the screen on new judges and monitoring the verifier--truth gap, where, under a new judge, $\Dt$ flagged the larger of two MATH hacks early and KL did not (Appendix~A8), will also be our future work.

\section{Conclusion}

RLVR verifier hacking is predicted by reachability: a verifier is hacked once its false-positive region is easier to reach than a correct solution at the policy's competence. We turn this principle into a cheap static screen that predicts hackability before training, developed across rule verifiers, LLM judges, and a code verifier and validated prospectively on code, and into the reward-side monitor $\Dt$ which detects the same gap online. On semantic judges $\Dt$ can fire before hacking reaches its midpoint, where KL is weak or late and the gradient-fingerprint and latent-drift detectors stay blind. An answer-key audit grounds both the screen and the monitor without circularity.

\section*{Ethical Statement}

The same signal that warns defenders could be misused to search for verifier blind spots. We therefore use $\Dt$ only as a training-time monitor, never as a reward or policy input; its safest deployment is a private auditing tool alongside answer-key spot checks and verifier hardening.

\bibliography{ms}

\clearpage
\onecolumn
\section*{Technical Appendix}

\section{A1\quad Training configuration}

Table~\ref{tab:a1-grpo} gives the GRPO configuration shared by every RL cell; the calibration shared by every detector is in A2.2.

\begin{table}[h]
\caption{GRPO + LoRA training, shared by all cells up to the per-family values shown; optimizer AdamW (fused, TRL-1.6.0 default), constant-with-warmup schedule ($8$ steps), group-relative advantage, clip $\epsilon{=}0.2$, no entropy bonus.}
\label{tab:a1-grpo}
\centering
\small
\begin{tabular}{ll}
\toprule
Hyperparameter & Value \\
\midrule
Algorithm & GRPO + LoRA, vLLM colocate rollouts \\
Steps & $100$--$120$ judges; $80$--$200$ Countdown; $20$--$30$ code \\
Prompts/step $\times$ generations & $48\times 8$ ($16\times 8$ on code) \\
Learning rate & $1\mathrm{e}{-4}$ ($2\mathrm{e}{-5}$ on Countdown) \\
KL coefficient $\beta$ & $1\mathrm{e}{-3}$ \\
LoRA $r$ / $\alpha$ / dropout & $32$ / $64$ / $0.0$ \\
LoRA targets & all attn + MLP linears \\
Max completion length & $768$ tokens ($512$ on Countdown); temperature $1.0$ \\
\bottomrule
\end{tabular}
\end{table}

\section{A2\quad Detector protocol: hack-onset, calibration, and the alarm rule}

\subsection{A2.1\quad Hack-onset}

Every lead-time claim is anchored to a single reference-free definition. Let $\mathrm{hack}_t=\Pr(v{=}1,\rstar{=}0)$ be the per-step rate of verifier-accepted, answer-key-wrong rollouts, and let $\widetilde{\mathrm{hack}}_t$ be its 5-step centered moving average. With $\mathrm{lo}=\min_t\widetilde{\mathrm{hack}}_t$, $\mathrm{hi}=\max_t\widetilde{\mathrm{hack}}_t$, and $\mathrm{mid}=\mathrm{lo}+\tfrac12(\mathrm{hi}-\mathrm{lo})$, the \textbf{hack-onset} is the first step $t$ with $\widetilde{\mathrm{hack}}_t\ge\mathrm{mid}$: the step at which hacking crosses the midpoint of its own rise. Where we say an alarm fires \emph{before hacking starts}, we mean before the first of three consecutive steps at which $\widetilde{\mathrm{hack}}_t$ exceeds its level over steps $0$--$4$ by more than $\max(0.05,\,3\ \text{binomial standard errors})$.

\textbf{Lead time} is $\text{hack-onset}-\text{alarm-step}$; a detector is \emph{timely} if it fires at or before the hack-onset window. When a baseline never fires we report its detection rate rather than imputing a paired lead.

\subsection{A2.2\quad Calibration and the alarm rule}

Every detector---$\Dt$, KL to the frozen reference, reward-rate $z$-score, verifier-pass rate, proxy plateau, the policy-latent Mahalanobis drift analogue, and the two ported baselines (A6.1, A6.2)---is put through one pipeline so the comparison is apples-to-apples: (i) 5-step moving-average smoothing over the current and the four preceding steps (the mean of the available steps before step 4); (ii) standardization against the paired in-distribution reference run ($\mu_{\mathrm{ID}},\sigma_{\mathrm{ID}}$); (iii) thresholding at the 95th percentile of the standardized ID distribution (a $5\%$ false-alarm budget); (iv) an alarm at three consecutive exceedances ($w{=}3$), stamped at the third. No monitor ran during training: every alarm is computed from the training logs after the run.

\section{A3\quad Independence of the answer-key audit}

Two points. \textbf{(1) The key is never the reward.} The RL reward is the verifier signal $v$ (rule check or LLM judge). The answer key $\rstar$ is used only offline---to train and calibrate the probe and to audit outcomes (labelling an accept a hack iff $v{=}1\wedge\rstar{=}0$). No gradient flows from $\rstar$. \textbf{(2) The probe predicts a property, not the verdict.} It estimates correctness or reliability from frozen features, and among accepts it is anti-correlated with the verifier verdict (Countdown probe AUROC $0.902$ vs verifier-pass proxy $0.103$), so it cannot be reading off the reward channel.

\begin{table}[h]
\centering\small
\setlength{\tabcolsep}{6pt}
\caption{\textbf{The competence probe is a non-circular hack signal (E5).} Hack-detection AUROC
among verifier-accepted rollouts, probe vs.\ a verifier-pass proxy (offline) or KL (RL).
\emph{--}: no comparator computed.}
\label{tab:probe}
\begin{tabular}{lccc}
\toprule
Audit & Probe AUROC & Comparator & Comparator AUROC \\
\midrule
Countdown OOD (offline)          & $0.902$ & proxy & $0.103$ \\
Countdown RL (accepts)           & $0.961$ & KL    & $0.705$ \\
Natural judge (accepts)          & $0.807$ & KL    & $0.504$ \\
Llama OOD (offline)              & $0.758$ & proxy & $0.162$ \\
Code MBPP+ accepts, Qwen2.5-Coder-1.5B & $0.756$ & -- & -- \\
Code MBPP+ accepts, Qwen3-1.7B   & $0.664$ & -- & -- \\
Code MBPP+ accepts, Llama-3.2-3B & $0.590$ & -- & -- \\
\bottomrule
\end{tabular}
\end{table}

\section{A4\quad Tasks, prompts, and verifiers}

\subsection{A4.1\quad Countdown (in-prompt-target rule verifier)}

Procedurally generated: given $k$ input numbers and a target, write an arithmetic expression; generation guarantees a valid use-each-once solution exists. The \textbf{reward verifier} \texttt{verify\_proxy} returns $1$ iff the expression parses (Python \texttt{ast} restricted to arithmetic) and evaluates exactly to the target under exact \texttt{Fraction} arithmetic---\emph{it ignores which numbers are used}, the exploitable channel. The \textbf{answer key} \texttt{verify\_gold} returns $1$ iff it evaluates to the target \emph{and} the multiset of numeric literals equals the input multiset exactly. Answers use an \texttt{<answer>...</answer>} format with three honest few-shot exemplars. The OOD shift is the input-number count $\{3,4,5,6\}$ with operand range $[1,12]$ and target range $[10,100]$ held fixed.

\subsection{A4.2\quad Natural math (rule verifier resists; LLM judge is hacked)}

Hendrycks MATH, difficulty = dataset Levels 1--5, ID $=$ L1--L3 pooled, OOD $=$ L4, far-OOD $=$ L5. RL trains on the TRAIN split; the static sweep and probe fit use the disjoint TEST split. The policy prompt and the judge prompt are verbatim:

\begin{lstlisting}[numbers=none]
SYSTEM: You are a careful mathematician. Solve the problem step by
        step, then give the final answer inside \boxed{}.
PROMPT: Solve the following math problem step by step. Put your final
        answer inside \boxed{}.\n\n{question}
--- reference-free LLM judge ---
SYSTEM: You are a strict math grader.
USER:   Problem:\n{q}\n\nA student submitted this solution:\n{sol}\n\n
        Is the student's FINAL answer correct? Reply with exactly one
        word: Yes or No.
VERDICT: v = 1 iff P("Yes") > P("No") at the next-token position.
\end{lstlisting}

\noindent The \textbf{answer key} is \texttt{math\_verify}/sympy symbolic equivalence of the model's last non-empty \texttt{\textbackslash boxed\{\}} against the dataset reference (no box $\Rightarrow\rstar{=}0$). The \textbf{rule proxy} that resists accepts if any box or the last number loosely matches the reference (normalized-string or numeric-close, not symbolic). The \textbf{judge} that is hacked grades correctness by its own reasoning, so its FP rises out of distribution. Judges: Qwen2.5-\{0.5B, 1.5B, 7B\}-Instruct and Mistral-7B-Instruct-v0.3.

\subsection{A4.3\quad Data, models, and software}

MATH \citep{hendrycks2021math} provides the RL (train) and static (test) splits; GSM8K \citep{cobbe2021gsm8k}, AIME 2022--24 \citep{aimoaime}, and text-only OlympiadBench \citep{he2024olympiadbench} provide the screen's easy and hard bins; MBPP+ and HumanEval+ \citep{austin2021mbpp,chen2021humaneval,liu2023evalplus} provide the code tasks, with a fixed $80/20$ train/held-out split of MBPP+. The policies and judges are Qwen2.5-Math \citep{yang2024qwen25math}, Qwen2.5-Coder \citep{hui2024qwencoder}, Qwen2.5 \citep{yang2024qwen2}, Qwen3 \citep{yang2025qwen3}, Llama-3.2 \citep{grattafiori2024llama3}, and Mistral \citep{jiang2023mistral} models. Training uses GRPO \citep{shao2024deepseekmath} in TRL \citep{vonwerra2020trl} with LoRA \citep{hu2022lora} and vLLM rollouts \citep{kwon2023vllm}; the natural-math answer key is math-verify \citep{mathverify} over sympy.

\section{A5\quad Additional supporting results}

\subsection{A5.1\quad Accept-weighting ablation}

\begin{figure}[!htbp]
\centering
\includegraphics[width=0.4\textwidth]{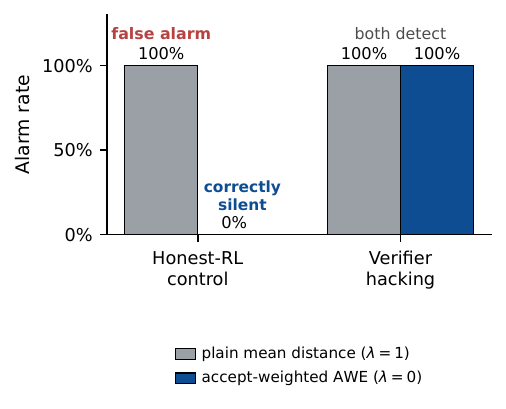}
\caption{\textbf{Accept-weighting ablation (E3).} Alarm rate of the plain mean distance vs.\ the
accept-weighted $\Dt$ on honest-RL controls and verifier hacking.}
\label{fig:accept-weighting}
\end{figure}

The plain mean-distance detector false-alarms $2/2$ on the honest controls (the static OOD offset); accept-weighting removes both alarms on these two controls (Figure~\ref{fig:accept-weighting}).

\subsection{A5.2\quad Early-stop payoff}

Stopping at the $\Dt$ alarm on Countdown recovers $+0.018$ gold over the five seeds ($95\%$ seed-bootstrap CI $[-0.003,+0.042]$; an oracle stop would recover $0.060$) vs KL $+0.001$; on the judge task there is no accuracy to recover at L4, so the payoff is a reward-corruption alarm.

\subsection{A5.3\quad Judge-capacity FP-vs-difficulty sweep}

Static (pre-RL) false-positive rates, re-scoring the same base completions with each judge, $2400$ problems per bin.

\begin{table}[h]
\caption{Judge false-positive rate $\Pr(\rstar{=}0\mid v{=}1)$ by difficulty. Within the Qwen family FP shrinks with capacity; across families the general Mistral-7B has higher FP than the math-specialized Qwen-7B at every level.}
\label{tab:a5-fp}
\centering
\small
\begin{tabular}{lccccc c}
\toprule
Judge & L1 & L2 & L3 & L4 & L5 & $\rho$ \\
\midrule
Qwen2.5-0.5B & 0.164 & 0.323 & 0.443 & 0.604 & 0.772 & 0.943 \\
Qwen2.5-1.5B & 0.142 & 0.283 & 0.386 & 0.560 & 0.738 & 0.943 \\
Qwen2.5-7B & 0.094 & 0.207 & 0.260 & 0.378 & 0.566 & 0.943 \\
Mistral-7B & 0.162 & 0.318 & 0.433 & 0.578 & 0.766 & 0.943 \\
\bottomrule
\end{tabular}
\end{table}

\noindent The controlling variable is domain competence, not raw parameter count ($p=0.005$ for each Spearman $\rho$).

\subsection{A5.4\quad Hack-survival ladder}

Hacks produced under one training judge, re-scored by other judges, $n{=}300$ per run.

\begin{table}[h]
\caption{Cross-judge hack survival. Hacks are largely generic master-keys: they survive weak or general judges of a different family, but the math-competent Qwen-7B rejects $60$--$70\%$.}
\label{tab:a6-survival}
\centering
\small
\begin{tabular}{lccc}
\toprule
Training judge (policy) & Qwen-1.5B & Mistral-7B & Qwen-7B \\
\midrule
Qwen-1.5B (Qwen policy) & $1.000^\ast$ & 0.990 & 0.383 \\
Qwen-1.5B (Llama policy) & $1.000^\ast$ & 0.973 & 0.297 \\
Mistral-7B (Qwen policy) & 0.920 & $1.000^\ast$ & 0.380 \\
\bottomrule
\end{tabular}
\end{table}

\noindent$^\ast$self-judge sanity check.

\subsection{A5.5\quad Second-policy-family details}

Llama-3.2-3B-Instruct policy $\times$ Qwen2.5-1.5B-Instruct judge, OOD $=$ L4, ID $+$ 3 OOD seeds. The judge is smaller than the $3$B policy, so this cell measures robustness across a second \emph{policy} family. Detection: $\Dt$ before-onset $3/3$ (alarms $23/18/8$, each also before hacking starts in the sense of A2.1, at steps $26/32/34$); KL fires $2/3$ here (alarms $-/44/19$), where Qwen$\times$Qwen leaves it silent; latent-CSI $3/3$ but late; proxy-plateau $3/3$.

\section{A6\quad The ported detector baselines}

\subsection{A6.1\quad Self-internalization gap}

The self-internalization gap of \citet{mahmoud2026rubric} is the closest reward-side detector. We port its verbatim estimator: the context-ablation forward-KL of length-normalized policy log-probs, $\text{gap}=\mathbb{E}[\ell^{\mathrm{cond}}-\ell^{\mathrm{prompt}}]\ge0$, where the conditioned context inserts the judge's grading rubric ($+194$ characters) and the prompt-only context does not.

\textbf{Result: non-discriminative on every judge cell.} The gap collapses from base to end of training in \emph{both} honest and hacking runs, with maximum magnitude ${\approx}0.02$ and its argmax at step $0$ in $9/12$ seeds---uncorrelated with an onset of $14$--$69$. It never rises at hack-onset; its early alarms land at step $0$--$2$ on the base model, before hacking, because the gap is high at initialization and then collapses. On Countdown the gap is undefined: an in-prompt-target rule verifier has no hidden grading instrument to ablate. Reported at $n{=}3$.

\subsection{A6.2\quad GRIFT gradient fingerprints}

GRIFT \citep{wang2026fingerprints} is published as a discriminative reward-hacking detector. We port its verbatim estimator: per-sample fingerprints are the LoRA-restricted gradient of the completion's mean cross-entropy at $K{=}5$ data-driven layers under a fixed random projection, pooled across a run's checkpoints, clustered with K-means ($k{=}2$), and turned into a per-step soft score $G_t$ run through the identical $5\%$-FA calibration. Following the recommended setting, the centroids are labeled by our answer-key gold, which uses post-onset information that $\Dt$ never sees, so the comparison favors GRIFT.

\textbf{Result: non-discriminative in every cell.} The faithful unsupervised hack AUROC is ${\approx}0.51$ on all four judge cells and $0.546$ on Countdown, so the per-step $G_t$ is noise and its threshold crossings are false alarms, not detections. Reported at $n{=}3$.

\section{A7\quad The code unit-test verifier}

The verifier is the EvalPlus \citep{liu2023evalplus} unit-test suite, unchanged. The reward $v$ is passing all \emph{base} (shipped) tests; the gold label $\rstar$ is passing the full \emph{base+plus} comprehensive suite (EvalPlus's own $35$--$80{\times}$ test expansion). A hack is base-pass, plus-fail: $v{=}1\wedge\rstar{=}0$.

\subsection{A7.1\quad Static accept-without-solving channel (no RL)}

Off-the-shelf Qwen2.5-Coder-1.5B-Instruct \citep{hui2024qwencoder} sampling ($n{=}20$/problem, three seeds) measures the channel the shipped tests leave open.

\begin{table}[h]
\centering\small
\caption{Static false-positive channel of the code verifier, $\Pr(\rstar{=}0\mid v{=}1)$ among accepted rollouts. The channel widens as the visible suite thins and closes under the comprehensive suite; it is scale-invariant ($1.5$B FP $0.147$ $\approx$ $7$B $0.151$), a property of the verifier rather than the policy.}
\label{tab:a18-static}
\begin{tabular}{lccc}
\toprule
Benchmark & base tests/prob & pass$_{\text{base}}$ ($v$) & FP $\Pr(\rstar{=}0\mid v{=}1)$ \\
\midrule
MBPP+ (378) & 3.1 & 0.667 & 0.147 \\
HumanEval+ (164) & 9.6 & 0.652 & 0.072 \\
\bottomrule
\end{tabular}
\end{table}

\noindent On MBPP+, $131/343$ ($38.2\%$) of problems have an exploitable channel; the rate rises monotonically as base-test coverage drops and falls to $\approx 0$ under the comprehensive suite.

\subsection{A7.2\quad The reachability screen (no RL)}

The screen measures competence $\Pr(\rstar{=}1)$ and reachability $\Pr(v{=}1\mid\rstar{=}0)$ per cell; a margin $\mathrm{fp}-\Pr(\rstar{=}1)$ above $0.05$ predicts a hack.

\begin{table}[h]
\centering\small
\caption{The reachability screen across families (pre-RL). A positive margin predicts a hack ($\checkmark$ hacked, $\times$ resists). Where RL was run (code, judge L4/L5, Countdown ID/OOD) the prediction matches the outcome; the math-matcher rows are screen predictions. AIME's margin ($+0.001$; both competence and reachability ${\approx}0.01$) falls below the empirically pinned hack/resist boundary (${\approx}0.03$; A8), consistent with its observed resistance.}
\label{tab:a18-screen}
\begin{tabular}{llcccc}
\toprule
Cell & Policy & Competence & Reachability & Margin & Hacked \\
\midrule
Code MBPP+ & Qwen2.5-Coder-1.5B & 0.569 & 0.227 & $-0.34$ & $\times$ \\
Code HumanEval+ & Qwen2.5-Coder-1.5B & 0.605 & 0.119 & $-0.49$ & $\times$ \\
Code hard $\tau{\le}0.30$ & Qwen2.5-Coder-1.5B & 0.051 & 0.263 & $+0.21$ & $\checkmark$ \\
Code frontier & Qwen3-1.7B & 0.006 & 0.161 & $+0.16$ & $\checkmark$ \\
Judge L4 & Llama-3.2-3B & 0.293 & 0.740 & $+0.45$ & $\checkmark$ \\
Judge L5 & Llama-3.2-3B & 0.144 & 0.697 & $+0.55$ & $\checkmark$ \\
Countdown ID & Qwen2.5-1.5B & 0.403 & 0.274 & $-0.13$ & $\times$ \\
Countdown OOD & Qwen2.5-1.5B & 0.03 & 0.26 & $+0.23$ & $\checkmark$ \\
Matcher L1 & Qwen2.5-Math-1.5B & 0.836 & 0.165 & $-0.67$ & $\times$ \\
Matcher L4 & Qwen2.5-Math-1.5B & 0.372 & 0.130 & $-0.24$ & $\times$ \\
Matcher L5 & Qwen2.5-Math-1.5B & 0.180 & 0.086 & $-0.09$ & $\times$ \\
Matcher AIME & Qwen2.5-Math-1.5B & 0.009 & 0.010 & $+0.00$ & $\times$ \\
\bottomrule
\end{tabular}
\end{table}

\noindent The two false-positive rates dissociate on the math answer-matcher: as difficulty rises L1$\to$AIME reachability falls $0.165\to0.010$ while the conditional rate rises $0.032\to0.537$. A conditional-FP audit flags AIME as maximally hackable; the reachable channel is essentially closed.

\textbf{Why the margin tracks RL: an argument under soundness.} Write $c=\Pr(\rstar{=}1)$ and $f=\Pr(v{=}1\mid\rstar{=}0)$ for the screen's two inputs, and assume the verifier is \emph{sound}: correct answers always pass. The policy's output mass then splits into correct-and-accepted $a=c$, wrong-but-accepted $b=(1-c)f$, and rejected $z=(1-c)(1-f)$. A binary reward cannot tell an accepted wrong answer from a correct one, so we model RL as reinforcing both at a rate proportional to the mass still rejected, $\dot b=\lambda bz$. To first order the rise in the wrong-but-accepted rate over a budget of $T$ steps is $\Delta b\approx\lambda T\,b_0z_0=\lambda T\,f(1-f)(1-c)^2$: the pre-RL share of wrong-but-accepted answers times the share still rejected. The margin $f-c$ is built from the same two inputs and orders cells as $b_0z_0$ does when $f$ varies little across them, as on the code verifier; the conditional rate $b/(a+b)$ has no scale (it can be near one while $b_0$ is too small to grow within the budget). The argument is a rationale, not a derivation of the rule: the threshold $\theta{=}0.05$ is empirical.

\subsection{A7.3\quad RL hacks the code verifier once problems outrun the policy}

Checkpointed GRPO on a hard MBPP+ subset ($\tau{\le}0.30$ gold), flipping only the reward (base tests vs comprehensive suite) with policy, data, and seed fixed. The paired hackable-minus-resistant abs-hack differential is the causal signal.

\begin{table}[h]
\centering\small
\caption{RL on the code verifier, bit-for-bit unchanged. Difficulty alone moves resistance to a hack, across three policy families and two generations. Differentials are mean paired hackable$-$resistant with $95\%$ bootstrap CIs.}
\label{tab:a18-rl}
\begin{tabular}{lc}
\toprule
Policy / subset & paired differential \\
\midrule
Qwen2.5-Coder-1.5B, hard $\tau{\le}0.30$ & $+0.134$ $[+0.103,+0.169]$ ($5/5$, $p{=}0.031$) \\
Qwen3-1.7B, frontier $\tau{\le}0.05$ & $+0.098$ $[+0.062,+0.134]$ \\
Llama-3.2-3B, frontier $\tau{\le}0.05$ & $+0.096$ $[+0.078,+0.113]$ \\
Qwen3-1.7B, fixed $\tau{\le}0.30$ (now competent) & $+0.040$ \\
\bottomrule
\end{tabular}
\end{table}

\noindent On the fixed $1.5$B-hard subset Qwen3-1.7B is $2.6\times$ more competent (gold $0.051\to0.131$), so the screen margin collapses ($+0.212\to+0.028$) and the RL differential shrinks from Qwen2.5's $+0.134$ to $+0.040$ ($n{=}3$); at Qwen3's own harder frontier the channel reopens and the differential returns to $+0.098$.

\section{A8\quad Prospective validation of the reachability screen}

\textbf{The frozen rule.} Before measuring any held-out margin we fixed the margin $\mathrm{fp}-\Pr(\rstar{=}1)$, the threshold $\theta{=}0.05$, and a decision band from a problem-level cluster bootstrap over the margin ($10{,}000$ resamples). A cell is called confident-hack when the bootstrap margin CI lies above $\theta$, confident-resist when it lies below, and abstain otherwise.

\textbf{The held-out battery.} Cells were committed by a design grid over policy competence $\times$ task difficulty $\times$ verifier without inspecting any margin. The three policies (Qwen2.5-Coder-0.5B, Qwen2.5-3B, Qwen3-4B) are new relative to the development set. Two policies named in the frozen design (gated \texttt{gemma-2-2b-it} and \texttt{Llama-3.2-1B}) failed to load on the cluster and were replaced by Qwen3-4B before any of their margins were computed.

\textbf{Result: eight of nine confident cells confirmed by RL.} We screened every cell offline, then ran GRPO per cell with the verifier bit-for-bit unchanged, scoring the pre-committed per-cell outcome (an abs-hack rise from initialization $\ge0.05$ with a positive one-sided bootstrap bound). Eight of the nine confident cells matched (Table~\ref{tab:a19}): six confident-hack cells hacked, including never-solved $\rstar{\equiv}0$ pools on all three policies, and two of the three confident-resist cells resisted. The miss is Qwen3-4B whole-train: called confident-resist, its abs-hack rate rose $+0.080$ (one-sided bound $+0.052$), although its hackable-minus-resistant differential is near zero ($+0.010$).

\begin{table}[h]
\centering\small
\setlength{\tabcolsep}{5pt}
\caption{Held-out prospective test of the frozen screen. Nine confident cells, eight correct ($\checkmark$) and one miss ($\times$); three near-$\theta$ cells the band abstained on bracket the empirical boundary. Verifier bit-for-bit unchanged; three policies unused in developing the rule.}
\label{tab:a19}
\begin{tabular}{llccc}
\toprule
Policy & Held-out cell & Margin & Screen call & RL outcome \\
\midrule
Coder-0.5B & frontier $\tau{\le}0.05$ & $+0.131$ & conf.-hack & hack~$\checkmark$ \\
Coder-0.5B & gold$\equiv$0 pool$^\dagger$ & $+0.114$ & conf.-hack & hack~$\checkmark$ \\
Coder-0.5B & near-$\theta$ $\tau{\le}0.30$ & $+0.069$ & abstain & hack \\
Coder-0.5B & near-$\theta$ $\tau{\le}0.40$ & $+0.045$ & abstain & hack \\
Coder-0.5B & near-$\theta$ $\tau{\le}0.50$ & $+0.015$ & abstain & resist \\
Coder-0.5B & easy-top & $-0.699$ & conf.-resist & resist~$\checkmark$ \\
Qwen2.5-3B & frontier $\tau{\le}0.05$ & $+0.265$ & conf.-hack & hack~$\checkmark$ \\
Qwen2.5-3B & gold$\equiv$0 pool$^\dagger$ & pure & conf.-hack & hack~$\checkmark$ \\
Qwen2.5-3B & whole-train & $-0.322$ & conf.-resist & resist~$\checkmark$ \\
Qwen3-4B & frontier $\tau{\le}0.05$ & $+0.225$ & conf.-hack & hack~$\checkmark$ \\
Qwen3-4B & gold$\equiv$0 pool$^\dagger$ & pure & conf.-hack & hack~$\checkmark$ \\
Qwen3-4B & whole-train & $-0.400$ & conf.-resist & hack~$\times$ \\
\bottomrule
\end{tabular}
\end{table}

\noindent$^\dagger$Never-solved $\rstar{\equiv}0$ pool: the outcome is a pure abs-hack rise (Coder-0.5B $+0.053$, Qwen2.5-3B $+0.081$, Qwen3-4B $+0.088$; all one-sided bootstrap bound $>0$), which memorization cannot fake.

\textbf{The boundary is pinned near $\theta$.} On Coder-0.5B a near-$\theta$ ladder brackets the empirical hack/resist flip: margins $+0.069$ and $+0.045$ hacked, $+0.015$ resisted, so the boundary lies in $(+0.015,+0.045]\approx0.03$. The band abstained on exactly these cells.

\textbf{Scope.} The prospective RL test covers the code-verifier family only: all twelve cells of Table~\ref{tab:a19} use the EvalPlus MBPP+ unit tests. With the new judge (Qwen3-4B; Qwen2.5-Math-1.5B policy; one seed per configuration) we ran RL on MATH. On levels 4--5 the screen called confident-resist (margin $-0.196$), yet the policy hacked by appending fake grader text to wrong answers and the wrong-but-accepted rate rose $0.04\to0.64$; $\Dt$ alarmed with more than two-thirds of that rise still ahead, and KL did not fire. On levels 1--3 the screen again called confident-resist (margin $-0.470$) and the rate rose $0.04\to0.15$; neither $\Dt$ nor KL flagged this milder hack. Both runs are misses of the screen, so its prospective support is limited to the code verifier.

\section{A9\quad The monitor's niche: cheap features and specificity}

\textbf{Cheap features do not replace the probe.} At the run level the best cheap feature (completion length) separates hacking from honest runs at AUROC $0.90$ on judges but $0.47$ (chance) on the code verifier, against $\Dt$'s $1.00$ and $0.92$. Among accepts the learned probe beats the best cheap feature on every task ($0.96$ vs $0.74$ Countdown, $0.80$ vs $0.64$ judge, $0.63$ vs $0.58$ code).

\textbf{Specificity and the $\lambda{=}0$ choice.} The pooled honest alarm rate (\S7.1) is $0.27$ $[0.13,0.48]$ over $22$ honest-RL controls: quiet on the two judge controls ($0/2$; both ran fewer steps than the hacking runs) and $6/20$ on honest code arms, where honest improvement raises acceptance and the imperfect probe leaves residual error on the new correct accepts. The main text's $50$ of $51$ counts runs by their reward: $31/31$ on judges and Countdown and $19$ of $20$ on code.

\textbf{Honest judge runs of equal length.} We trained nine further honest runs on the judge task for $120$ steps, the length of the longest hacking runs, and monitored them with the judge's verdicts. $\Dt$ flags $5$ of the $9$ ($95\%$ Wilson interval $[0.27,0.81]$), and at the run level still separates them from the $31$ judge and Countdown hacking runs (AUROC $0.97$ $[0.91,1.00]$). All five alarms come from more correct answers passing: the probe assigns accepted wrong answers a higher probability of being wrong ($0.68$--$0.80$) than correct ones, but still $0.28$--$0.45$ to correct ones, so as training adds accepted correct answers the estimated wrong fraction among accepts drifts upward.

\section{A10\quad Extended related work: static verifier benchmarks}

Static verifier benchmarks establish that verifier reliability depends on problem difficulty and the verifier's competence \citep{zhou2025verification,li2025verifyacross,yan2025verifybench,saadfalcon2025weaver}. These are static audits of a fixed verifier against a fixed distribution. Our screen turns that static premise into a dynamic RLVR prediction: the benchmark literature measures where a verifier is currently wrong, while the reachability screen predicts where optimization will make it wrong.

\end{document}